%% file: coling_latex.tex
\pdfoutput=1
\documentclass[11pt]{article}

\usepackage[preprint]{coling}

\usepackage{times}
\usepackage{latexsym}

\usepackage[T1]{fontenc}

\usepackage[utf8]{inputenc}

\usepackage{microtype}

\usepackage{inconsolata}

\usepackage{graphicx}
\usepackage{capt-of}
\usepackage{array}
\usepackage{tabularx}
\usepackage{booktabs}
\usepackage{xcolor}
\usepackage{stfloats}

\title{AMSAgent: An End-to-End Framework for Blood-Culture Review and Antimicrobial Stewardship}

\author{
  \textbf{Minghan Wang\textsuperscript{1}},
  \textbf{Ye Bai\textsuperscript{2}},
  \textbf{Kirsty Sim\textsuperscript{3}},\\
  \textbf{Philip Rawson-Harris\textsuperscript{3}},
  \textbf{Iain Abbott\textsuperscript{3,4}},
  \textbf{Yasmeen George\textsuperscript{1}}\\
  \textsuperscript{1}Department of Data Science \& AI, Monash University\\
  \textsuperscript{2}Faculty of Medicine, Dentistry and Health Sciences, University of Melbourne\\
  \textsuperscript{3}The Alfred Hospital, Bayside Health\\
  \textsuperscript{4}School of Translational Medicine, Monash University\\
  \texttt{\{minghan.wang,yasmeen.george,iain.abbott\}@monash.edu}\\
  \texttt{ye.bai2@student.unimelb.edu.au}\\
  \texttt{\{kirsty.sim,p.rawsonharris\}@alfred.org.au}
}

\begin{document}
\maketitle
\input{sections/0-Abstract}
\input{sections/1-Introduction}
\input{sections/3-ClinicalSetting}
\input{sections/4-SystemDesign}
\input{sections/5-Evaluation}
\input{sections/6-Conclusion}
\input{sections/8-Ethics}

\bibliography{custom,additional}

\input{sections/appendix}

\end{document}

%% file: sections/0-Abstract.tex

\begin{abstract}
Review of positive blood cultures for treatment advice and antimicrobial stewardship (AMS) requires clinicians to combine microbiology findings with longitudinal patient records and clinical guidance. Existing clinical LLM applications often address individual questions rather than the complete review workflow. We present \textbf{AMSAgent}, an end-to-end framework that adapts heterogeneous clinical data and supports blood-culture review through either task-level LLM Reasoning or tool-using Agentic Reasoning. Both modes follow a shared 24-task specification and produce a structured Clinical Review Report. A clinician-facing interface allows reviewers to inspect patient evidence and Clinical Knowledge citations, record task-level clinical assessments, and examine execution diagnostics. We evaluate AMSAgent on 100 retrospective cases: 50 from MIMIC-IV and 50 from Alfred data.\footnote{The Alfred data are de-identified clinical records from a January-December 2025 bloodstream-infection cohort at The Alfred Hospital, a tertiary referral hospital in Melbourne, Australia.} Both modes achieved high patient-evidence factuality and task completeness. In a preliminary clinician assessment of the Alfred cases, Agentic Reasoning achieved higher agreement than LLM Reasoning on antimicrobial coverage (88\% vs. 70\%) and the need for treatment changes (94\% vs. 86\%).\footnote{Code: \url{https://github.com/yuriak/AMSAgent}}
\end{abstract}

%% file: sections/1-Introduction.tex
\section{Introduction}

\begin{figure}
    \centering
    \includegraphics[width=1\columnwidth]{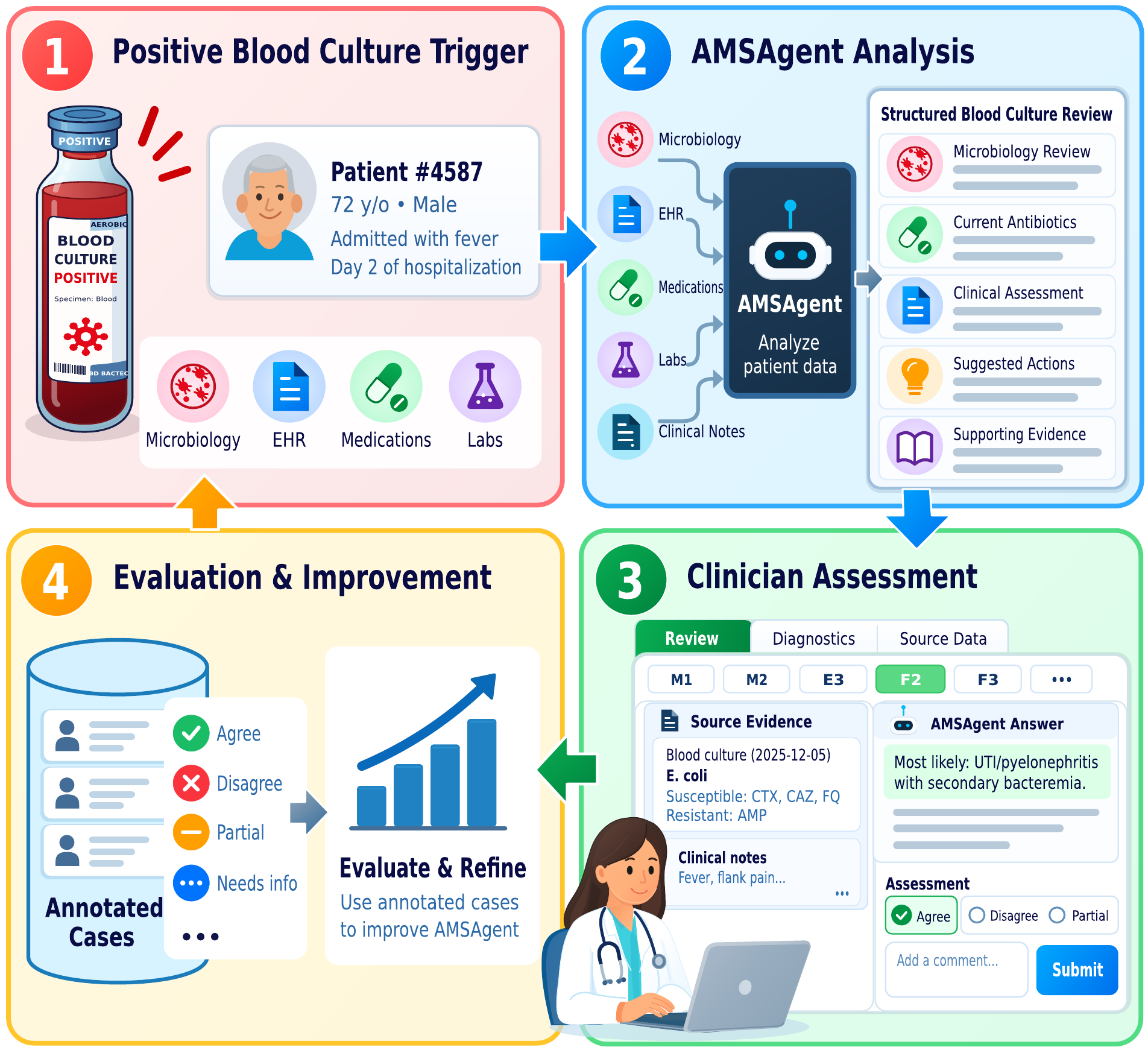}
    \caption{AMSAgent workflow from a positive blood-culture trigger to clinician review. The system analyses patient records and produces a structured report with supporting evidence. Clinicians can inspect the sources and record their clinical assessment of the generated report for subsequent evaluation.}
    \label{fig:amsagent-workflow}
    \vspace{-1em}
\end{figure}

Antimicrobial treatment is a common part of hospital care, but choosing and adjusting therapy often requires clinicians to combine microbiology findings with information from the wider electronic health record (EHR). Antimicrobial stewardship (AMS) teams review such cases to support appropriate antimicrobial use~\citep{barlam2016stewardship}. A positive blood culture is one important trigger for this review. The team must determine the clinical significance of the result and whether the patient's current treatment should change. Recent work also shows that antimicrobial prescribing remains a challenging setting for large language models (LLMs), especially when decisions depend on real clinical data rather than curated vignettes~\citep{sannathimmappa2026large,devito2025prescribing,maillard2024bloodstream}. Figure~\ref{fig:amsagent-workflow} illustrates the clinician-facing workflow supported by AMSAgent.

Clinical LLM research has increasingly moved beyond medical question answering toward reasoning over real patient records~\citep{MedAlign}. Models have also been given tools to query and analyse structured EHR data~\citep{EHRAgent,ReflecTool}, while infectious-disease decision-support systems have begun to combine patient information with external clinical knowledge~\citep{zhang2026large}. Together, these studies address important parts of clinical reasoning, but an end-to-end blood-culture review requires integration with hospital data and a clinician-verifiable report.

We present \textbf{AMSAgent}, an end-to-end system for blood-culture review and AMS. Source-specific data preparation accommodates differences between hospital and research EHRs. LLM Reasoning works from a prepared patient summary, whereas Agentic Reasoning can inspect case-level records and use tools directly. Both modes answer the same clinical tasks and produce a common report for clinician review against patient data. Our contributions are:
\begin{itemize}
    \item We identify an integration gap between existing clinical LLM methods and the end-to-end workflow required for blood-culture AMS.
    \item We develop AMSAgent, a unified framework integrating two reasoning paradigms with adaptable EHR processing and evidence-linked clinical review.
    \item We evaluate both reasoning modes on 100 clinical cases from MIMIC-IV and Alfred through automated evaluation, complemented by a preliminary clinician assessment on Alfred.
\end{itemize}

%% file: sections/3-ClinicalSetting.tex
\section{Clinical Setting \& Requirements}

\begin{figure*}[t]
    \centering
    \includegraphics[width=\textwidth]{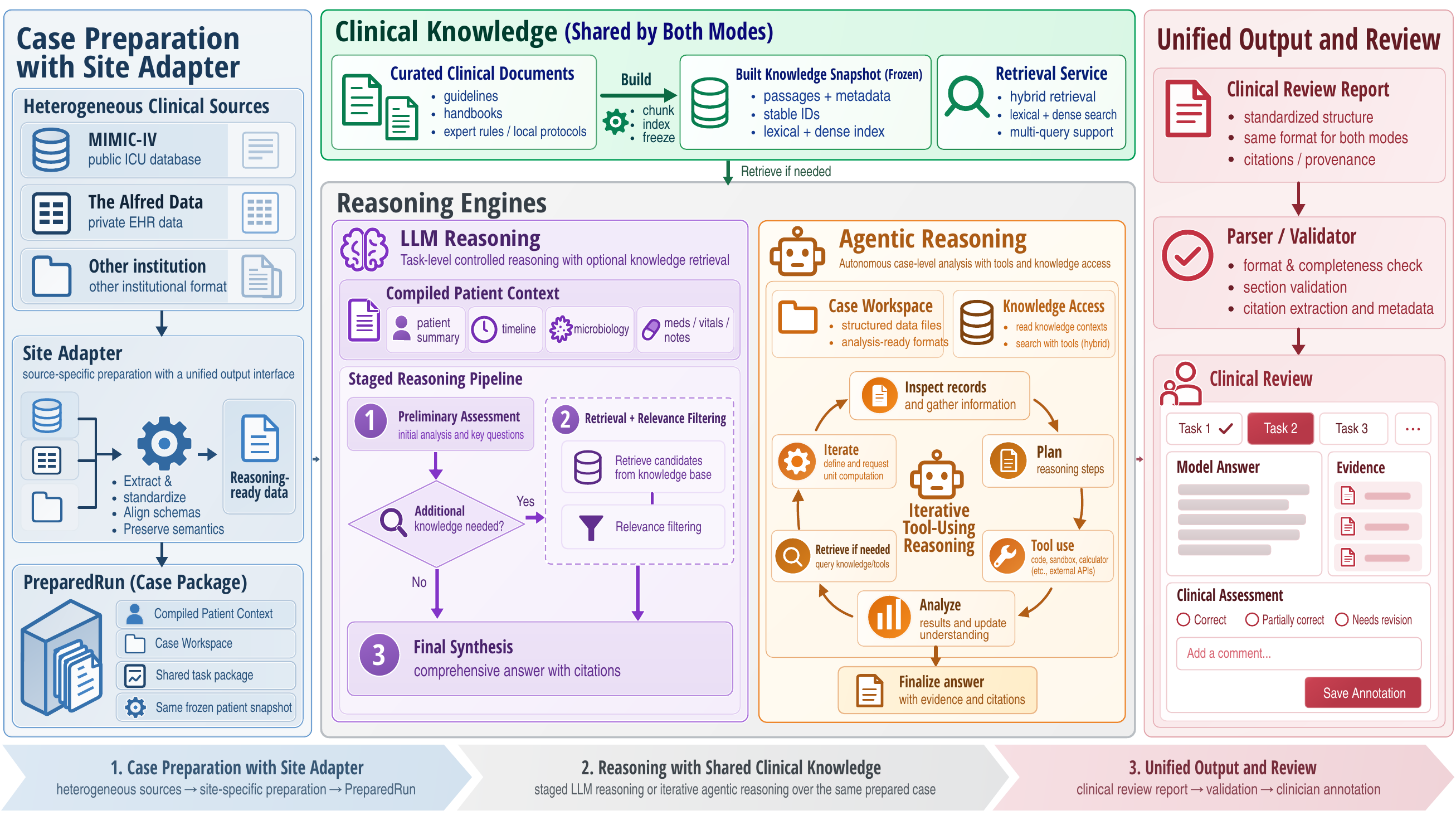}
    \caption{Overview of AMSAgent. Source-specific Site Adapters prepare a fixed patient snapshot with separate representations for LLM Reasoning and Agentic Reasoning. Both reasoning paths access shared Clinical Knowledge and produce Clinical Review Reports in a common format for clinician review and assessment.}
    \label{fig:amsagent-architecture}
    \vspace{-0.5em}
\end{figure*}

After a blood culture becomes positive, the AMS team reviews the result in the context of the patient's current care. The review asks whether the finding is clinically significant, what infection syndrome or source is most likely, and whether current antimicrobial treatment remains appropriate. It may also lead to recommendations on treatment duration, further investigation, source control, or specialist review.

Relevant supporting evidence is distributed across the patient record. Microbiology and treatment history must be considered alongside the clinical course and other investigations. For example, identifying the likely source may require microbiology results, imaging, and clinical notes, while treatment decisions also depend on antimicrobial susceptibility findings and clinical response.

To operationalize this review, the clinical team defined a \textbf{Blood Culture AMS Task Package} based on routine review practice. It contains 24 questions (tasks) in three groups: six microbiology questions (M1-M6), ten questions covering the relevant patient record (E1-E10), and eight questions covering the final clinical assessment and antimicrobial recommendations (F1-F8). The complete task list is provided in Table~\ref{tab:task-package}.

The system must prepare records from different EHR sources for clinical reasoning, support the interpretation of patient data and treatment recommendations using supplied clinical references, and present the results with supporting evidence for clinician review.

%% file: sections/4-SystemDesign.tex
\section{AMSAgent System}

\subsection{System Overview}

AMSAgent supports antimicrobial stewardship review of positive blood-culture cases. Given a case and the time at which it is to be reviewed, the system prepares the available patient records, answers the clinical questions defined by the AMS team, and presents a structured report with supporting evidence for clinician review.

Figure~\ref{fig:amsagent-architecture} illustrates the system architecture. Source-specific data preparation produces two representations of the same patient record for task-level LLM Reasoning and case-level Agentic Reasoning. Both modes can draw on a shared collection of clinical references (Clinical Knowledge) and generate reports in a common format, allowing clinicians to inspect the findings and assess individual answers through the same review interface.

\subsection{Data Preparation and Patient Representation}

Hospital EHRs differ in how they organize records, name fields, and represent clinical events over time. AMSAgent addresses this heterogeneity through a pluggable \textbf{Site Adapter}, which organizes extracted clinical records into a \textbf{PreparedRun}: a snapshot of the patient information available at a specified review time. We provide reference Adapters for MIMIC-IV~\citep{PhysioNet-mimiciv-3.1,pollard_physionet_2026,johnson2023mimic} and Alfred data. Other institutions can implement their own Adapters while reusing the rest of the system. Appendix~\ref{sec:additional-evaluation} describes the upstream data extraction and preparation for both sources.

To support different forms of reasoning over the same patient information, each Adapter produces two representations. The \textbf{Compiled Patient Context} presents the case as clinician-readable Markdown that can be passed directly to an LLM. The \textbf{Case Workspace} contains structured case-level files and a Data Dictionary describing their fields and relationships, allowing a tool-using agent to locate and analyse records programmatically.

\subsection{Clinical Knowledge}

While patient records provide case-specific information, interpreting microbiology findings and assessing antimicrobial treatment often require additional clinical guidance. AMSAgent incorporates this information through a configurable \textbf{Clinical Knowledge} collection built from institution-supplied documents, such as professional guidelines, published medical literature, and local hospital protocols. This collection can be updated independently of the patient data.

The knowledge builder processes supported text sources, including Markdown, CSV/TSV tables, and plain-text documents, into passages with stable identifiers and source provenance, so that clinicians can trace citations in a report back to their sources. To retrieve relevant passages, the system combines BM25~\citep{robertson2009bm25} and dense retrieval using an open-source embedding model\footnote{\url{https://huggingface.co/BAAI/bge-small-en-v1.5}}, fusing their rankings with reciprocal rank fusion~\citep{cormack2009rrf}. Both reasoning modes access the same collection, and Agentic Reasoning can also inspect the original source documents.

For our evaluation, we indexed 1,531 passages from the renal dosing subset of Therapeutic Guidelines (eTG) and four resources from the European Committee on Antimicrobial Susceptibility Testing (EUCAST) covering clinical breakpoints, expected phenotypes, and expert rules~\citep{therapeuticGuidelines2026,eucastBreakpoints2026,eucastExpectedPhenotypes,eucastExpertRules}, as summarized in Table~\ref{tab:clinical-knowledge}.

\begin{table}[t]
\centering
\small
\resizebox{\columnwidth}{!}{
\begin{tabular}{llr}
\toprule
Source & Format & Passages \\
\midrule
eTG Renal dosing subset & Markdown & 86 \\
EUCAST Clinical Breakpoints & TSV & 1,341 \\
EUCAST Expected Resistant Phenotypes & Markdown & 65 \\
EUCAST Expected Susceptible Phenotypes & Markdown  & 26 \\
EUCAST Expert Rules & Markdown  & 13 \\
\midrule
Total & & 1,531 \\
\bottomrule
\end{tabular}
}
\caption{Clinical Knowledge snapshot used in the evaluation. Passage counts represent indexed passages.}
\label{tab:clinical-knowledge}
\vspace{-1em}
\end{table}

\subsection{Reasoning Engines}

The two reasoning modes differ in their unit of analysis. LLM Reasoning treats the 24 questions as independent tasks, whereas Agentic Reasoning handles them within a single case-level analysis.

\paragraph{LLM Reasoning.}
The clinical questions are related, but their dependencies do not follow a simple fixed sequence. Chaining their generated answers would risk propagating earlier errors and accumulating unnecessary context. LLM Reasoning therefore answers each task independently from the \textbf{Compiled Patient Context}, without passing other tasks' answers into its prompt. The 24 task requests can run in parallel, and their results are assembled into a single Clinical Review Report.

Independent execution also allows each task to use Clinical Knowledge selectively. Questions requiring only patient facts are answered directly. For tasks that may need external guidance, a preliminary assessment determines whether retrieval is needed and generates queries when appropriate. The retrieved passages are filtered for relevance before a fresh model call produces the final task answer.

\paragraph{Agentic Reasoning.}
Agentic Reasoning works within the \textbf{Case Workspace}, where the patient records are read-only and Clinical Knowledge source documents are available for inspection when configured. Separate writable locations hold intermediate analyses and the final report.

Given the full task list, the agent decides which records to inspect and how to analyse them. It can run Python or shell commands, search Clinical Knowledge, and combine findings across files. Once the analysis is complete, the agent writes the 24-task report to \texttt{ANALYSIS.md} and submits it through the \texttt{submit} tool. The model-tool interaction uses mini-SWE-agent~\citep{miniSWEAgent,yang2024sweagent}; Python and shell commands run inside a restricted Bubblewrap environment.

\subsection{Application and Clinical Review}

\begin{figure*}[t]
    \centering
    \includegraphics[width=0.98\textwidth]{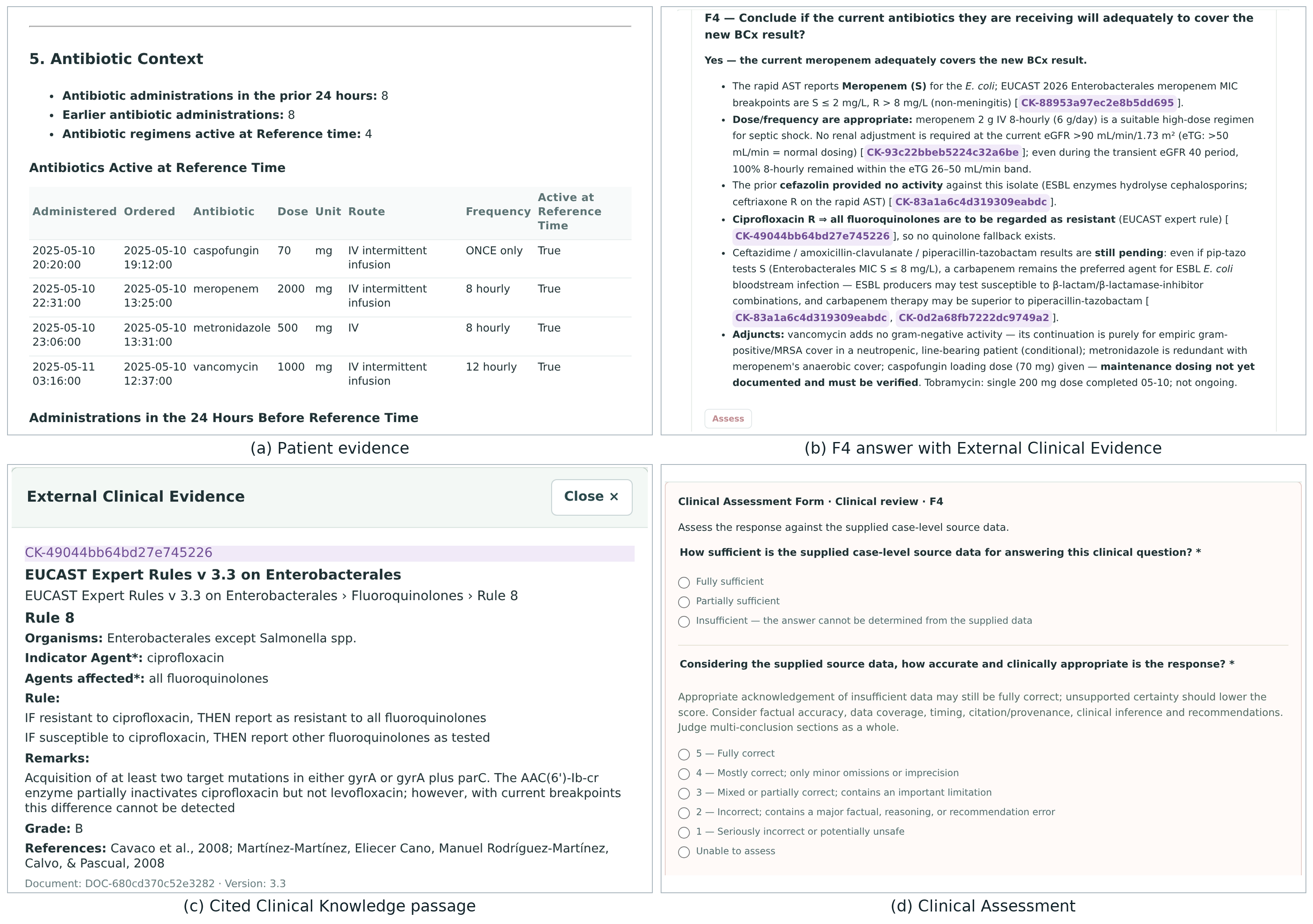}
    \caption{Clinical review of an Alfred blood-culture case: (a) antimicrobial records in Patient Context, (b) Agentic Reasoning's assessment of antimicrobial coverage (F4) with External Clinical Evidence citations, (c) cited EUCAST Expert Rules passage on fluoroquinolone resistance, and (d) unfilled Clinical Assessment form. }
    \label{fig:review-interface}
\end{figure*}

AMSAgent is a deployable application with a web interface and a command-line interface for batch execution. Once a case has been prepared by its Site Adapter, users can initiate an \textbf{Analysis Run}, which applies a reasoning configuration to the PreparedRun. Multiple runs can reuse the same prepared case, allowing their reports to be reviewed against identical patient evidence.

Figure~\ref{fig:review-interface} illustrates how clinicians review the generated reports. They can examine individual task answers and follow references in the report to the corresponding patient records or cited Clinical Knowledge passages. After inspecting the evidence, clinicians record their assessments using configurable task-level forms.

To understand how an answer was produced, reviewers can also inspect the retrieval decisions and passages used in LLM Reasoning, or the sequence of model-tool interactions in Agentic Reasoning. Both reports and clinical assessments can be exported for subsequent evaluation. Appendix~\ref{sec:review-audit} provides further details of the review interface.

%% file: sections/5-Evaluation.tex
\section{System Evaluation}

\input{tables/quality}
\input{tables/operation}

\subsection{Experimental Setup}

We evaluate AMSAgent on 100 retrospective blood-culture cases involving two bacterial species: \textit{Escherichia coli} and \textit{Klebsiella pneumoniae}, with 50 cases each from MIMIC-IV and Alfred. To limit computational costs, from the eligible pools of 144 MIMIC-IV and 255 Alfred cases, we retain 10 cases per source selected for diversity during system development and randomly sample another 40 from each remaining pool. Table~\ref{tab:cohort-characteristics} summarizes the cohort characteristics, and Appendix~\ref{sec:additional-evaluation} describes data preparation and case selection in detail.

To compare the two reasoning modes under the same conditions, we prepare each case once and use the same PreparedRun, Blood Culture AMS Task Package, and fixed Clinical Knowledge collection for both modes. The patient snapshot is restricted to information available at the time of final antimicrobial susceptibility testing (AST) results for MIMIC-IV and rapid AST results for Alfred. Both modes use Qwen3.8-27B~\citep{qwen38model} as the generator, yielding 200 Clinical Review Reports.

\subsection{Evaluation Protocol}

We assess the generated reports along three dimensions: factual accuracy about the patient, coverage of the information required by the clinical questions, and support for statements that cite external clinical knowledge. We use Baichuan-M2-32B~\citep{baichuanM2} as an LLM-as-a-judge to make the individual judgments against patient records and cited passages, without revealing the reasoning-engine identity. We calculate the scores from these judgments for each dataset and reasoning mode, pooling the corresponding counts across cases. Appendix~\ref{sec:evaluation-methodology} provides further details of the evaluation criteria and scoring rules.

\paragraph{Factuality.}
For the microbiology and EHR review questions (M1-M6 and E1-E9), we identify individual factual statements about the patient and ask the judge whether each is supported by the patient record. Factuality is the number of supported statements divided by the total number of these statements, including those contradicted by or not established by the record. This measures accuracy in reporting patient information rather than the clinical appropriateness of treatment recommendations.

\paragraph{Completeness.}
Each of the 24 clinical questions has a set of information requirements. For example, a review of current antimicrobial therapy (E3) should identify the agents, their doses and frequencies, and their routes of administration. Completeness is the proportion of applicable requirements addressed by the answers. Correctly acknowledging unavailable information also satisfies a corresponding requirement. We additionally report Fully Complete Tasks, the proportion of tasks with applicable requirements in which every such requirement is met.

\paragraph{Knowledge grounding.}
To assess the use of external clinical knowledge, the judge determines whether each cited Clinical Knowledge passage supports the statement for which it is cited. Citation Support is the average score over citations that identify a passage in the collection, with full, partial, and no support receiving scores of 1, 0.5, and 0, respectively. To measure the amount and breadth of supporting evidence, we also report the average numbers of fully supported citations and distinct fully supported passages per case, including cases without citations.

\subsection{System Quality Results}

All 200 final reports contain sections for the 24 clinical questions. As shown in Table~\ref{tab:quality}, both reasoning modes achieve high factuality and completeness across both datasets. LLM Reasoning has slightly higher factuality, whereas Agentic Reasoning addresses more of the required information. The lower factuality of Agentic Reasoning is mainly associated with more statements judged not to be established by the record, rather than more contradictions (Appendix~\ref{sec:additional-results}).

Agentic Reasoning also produces more supported citations and cites a wider range of supporting passages, while Citation Support remains comparable between the two modes. Thus, its broader use of Clinical Knowledge does not consistently translate into a higher level of support for individual citations. See Appendix~\ref{sec:citation-distribution} for further analysis of how knowledge use varies across clinical tasks.

\subsection{Preliminary Clinician Assessment}

The automated metrics assess report quality and evidence support but do not establish whether clinical decisions agree with those of a physician. To assess this aspect, a clinical microbiologist and infectious diseases physician reviewed the raw data for the same 50 Alfred cases and provided judgments on two key decisions: whether current antimicrobial coverage is adequate (F4) and whether therapy should change (F5). For each decision, we recorded binary agreement between each engine's answer and the clinician's judgment.

\begin{table}[t]
\centering
\small
\begin{tabular}{lrr}
\toprule
Clinical assessment & LLM & Agentic \\
\midrule
F4: Adequate coverage & 70\% & \textbf{88\%} \\
F5: Need to change therapy & 86\% & \textbf{94\%} \\
\bottomrule
\end{tabular}
\caption{Agreement with the clinician's assessment on 50 Alfred cases for each reasoning mode.}
\vspace{-1.5em}
\label{tab:clinician-assessment}
\end{table}

Agentic Reasoning achieved higher clinician agreement on both decisions (Table~\ref{tab:clinician-assessment}). It identified all 15 cases in which the clinician judged current antimicrobial coverage inadequate, whereas LLM Reasoning missed two. These results illustrate that high factuality and completeness alone do not capture differences in agreement on clinical decisions.

\subsection{Inference Resource Usage}

LLM Reasoning processes the patient context separately for each task, whereas Agentic Reasoning accumulates context and tool results over the course of a case-level analysis. Table~\ref{tab:operational} reports median resource usage per case. Agentic Reasoning uses 2.6-3.2 times as many input tokens as LLM Reasoning but generates 78-80\% fewer output tokens, based on the ratios of group medians. It also makes fewer model calls and Clinical Knowledge searches while performing additional tool interactions.

These differences reflect the two modes' execution patterns: LLM Reasoning offers independent, parallel task execution with selective knowledge retrieval, while Agentic Reasoning supports iterative exploration and ad hoc analysis across patient records. The latter's greater input-token usage is therefore an important consideration alongside its higher completeness and clinician agreement in our evaluation.

%% file: tables/quality.tex
\begin{table*}[t]
\centering
\small
\resizebox{\textwidth}{!}{
\begin{tabular}{llcccccc}
\toprule
Dataset & Engine & Factuality & Completeness & \shortstack{Fully\\complete} & \shortstack{Citation\\support} & \shortstack{Supported citations\\per case} & \shortstack{Unique supported\\passages/case} \\
\midrule
MIMIC-IV & LLM & 99.11 & 98.31 & 98.17 & 62.29 & 2.08 & 1.30 \\
MIMIC-IV & Agentic & 98.55 & 99.34 & 99.25 & 63.51 & 4.16 & 3.42 \\
\addlinespace[2pt]
Alfred & LLM & 98.92 & 99.08 & 98.67 & 67.24 & 2.64 & 2.16 \\
Alfred & Agentic & 97.81 & 99.75 & 99.58 & 66.44 & 3.24 & 2.60 \\
\bottomrule
\end{tabular}
}
\caption{System quality on the 100-case evaluation. Factuality, completeness, fully complete tasks, and citation support are percentages.}
\label{tab:quality}
\vspace{-1em}
\end{table*}

%% file: tables/operation.tex
\begin{table*}[t]
\centering
\small
\resizebox{\textwidth}{!}{
\begin{tabular}{llccccc}
\toprule
Dataset & Engine & Input tokens & Output tokens & Model calls & Knowledge searches & Tool calls \\
\midrule
MIMIC-IV & LLM & 553,051.5 & 210,640 & 52 & 27 & N/A \\
MIMIC-IV & Agentic & 1,433,233.5 & 43,075.5 & 27 & 8 & 35.5 \\
\addlinespace[2pt]
Alfred & LLM & 402,232 & 198,781 & 51 & 24 & N/A \\
Alfred & Agentic & 1,279,742.5 & 42,962 & 25.5 & 6.5 & 34 \\
\bottomrule
\end{tabular}
}
\caption{Median recorded per-case generation statistics. Token counts include model-side generation traces.}
\label{tab:operational}
\end{table*}

%% file: sections/6-Conclusion.tex
\section{Conclusion}


AMSAgent integrates EHR preparation, two reasoning modes, and clinician review into a unified workflow for blood-culture AMS. Across 100 retrospective cases, both modes generated high-quality structured reports, with Agentic Reasoning achieving higher task completeness and greater agreement in the preliminary clinician assessment. Its extensible architecture and user-friendly review interface provide a practical platform for research and healthcare institutions to integrate AI-assisted AMS into their local workflows and further refine the system through clinician feedback.

%% file: sections/8-Ethics.tex
\section*{Ethics Statement}

The Alfred component of this study was conducted under ethics approval for Project 211/26, \textit{Bloodstream infection antimicrobial stewardship using artificial intelligence (BSI-AMS-AI)}, which authorized the research to commence at the study site. MIMIC-IV is a deidentified, credentialed-access research dataset~\citep{PhysioNet-mimiciv-3.1,pollard_physionet_2026,johnson2023mimic}, and its use in this study followed the applicable access and data-use requirements. All analyses were retrospective. AMSAgent was evaluated as a clinician-review system and was not used to make or execute treatment decisions in patient care.

%% file: sections/appendix.tex
\clearpage
\appendix
\section*{Appendix}
\label{sec:appendix}

\section{Blood Culture AMS Task Package}
\label{sec:task-package}

The Blood Culture AMS Task Package contains the 24 clinician-authored questions used by both reasoning engines. It specifies the information and clinical questions to be addressed in each report. In the task wording below, BCx denotes blood culture.

\begin{table*}[!b]
\centering
\setlength{\fboxsep}{5pt}
\fbox{
\begin{minipage}{\dimexpr\linewidth-2\fboxsep-2\fboxrule\relax}
\scriptsize
\setlength{\parindent}{0pt}
\setlength{\parskip}{2pt}

\begin{minipage}[t]{0.31\textwidth}
\textbf{Microbiology Review (M1-M6)}

\textbf{M1.} Confirm patient details using three identifiers: name, date of birth, and medical record number (MRN).\\
\textit{Considerations:} If any identifier cannot be found, report it as unavailable rather than inventing it.

\textbf{M2.} Confirm unique laboratory specimen number (also known as the accession number).

\textbf{M3.} What are the details of the positive BCx?\\
\textit{Considerations:} Growth in aerobic, anaerobic, or both bottles; mono- or polymicrobial growth; blood draw site; collection-to-positive interval.

\textbf{M4.} How many BCx sets were collected from this patient within 24 hours of this set?

\textbf{M5.} Is this the patient's first positive BCx, or have there been previous positive cultures in the last 7 days?\\
\textit{Considerations:} If previous positives exist, whether they contain the same or a different species.

\textbf{M6.} Are there any other positive cultures from a different source collected from this patient in the last 7 days?\\
\textit{Considerations:} For example urine, aspirate, swab, or sputum.
\end{minipage}
\hfill
\begin{minipage}[t]{0.34\textwidth}
\textbf{EHR Review (E1-E10)}

\textbf{E1.} Is the patient admitted to hospital?\\
\textit{Considerations:} Admission status changes management and how the clinical team can be contacted.

\textbf{E2.} Which unit is the patient admitted under, and on which ward are they located?\\
\textit{Considerations:} The unit may indicate concurrent illness or suggest a likely source.

\textbf{E3.} What current antibiotic therapy are they receiving?\\
\textit{Considerations:} Agent, dose, frequency, and mode of administration.

\textbf{E4.} What prior antibiotic therapy have they received during this hospital admission?\\
\textit{Considerations:} Agent and timeline; single-dose or oral therapy; switches due to intolerance, adverse events, interactions, or suspected allergy.

\textbf{E5.} Does the patient have any allergies that mean a specific class of antibiotics should be avoided?\\
\textit{Considerations:} Whether reported reactions represent true allergy or an expected adverse reaction that may merit clarification.

\textbf{E6.} What are the current vital signs, and what were they in the preceding 48 hours and/or at the time the BCx was collected?\\
\textit{Considerations:} Temperature, blood pressure, heart rate, respiratory rate, oxygen saturation, illness severity, and trajectory.

\textbf{E7.} What are the results of their blood tests (white cell count and renal function)?\\
\textit{Considerations:} White cell count may support infection; renal function may affect dosing.

\textbf{E8.} Are there older positive microbiology results (in the last 6 months)?\\
\textit{Considerations:} Recurrent infection and prior antibiotic resistance.

\textbf{E9.} Have any radiology investigations been performed, and are reports available?\\
\textit{Considerations:} Whether the investigations suggest a source of infection.

\textbf{E10.} Review clinical notes.\\
\textit{Considerations:} Symptoms; treating-team assessment; concurrent conditions, devices, or source-control issues that may alter standard advice.
\end{minipage}
\hfill
\begin{minipage}[t]{0.31\textwidth}
\textbf{Clinical Assessment and Recommendations (F1-F8)}

\textbf{F1.} Determine how unwell the patient is.\\
\textit{Considerations:} If not improving, reassess source, diagnosis, and possible need for longer therapy.

\textbf{F2.} What is the most likely clinical syndrome (e.g., pyelonephritis, cholecystitis)?

\textbf{F3.} What is the source of the bacteraemia?\\
\textit{Considerations:} Same-organism cultures at another site may support a source; other microbiology may suggest an alternative or concurrent source.

\textbf{F4.} Conclude whether the current antibiotics adequately cover the new BCx result.\\
\textit{Considerations:} Dose and frequency; whether rapid susceptibility results indicate adequate coverage.

\textbf{F5.} Should the current antibiotics be changed?\\
\textit{Considerations:} Whether escalation or narrowing is appropriate for the new BCx result.

\textbf{F6.} Suggest a potential oral antibiotic follow-on option for this patient.\\
\textit{Considerations:} The treating team decides when an oral switch is clinically appropriate.

\textbf{F7.} Suggest a total duration of therapy.\\
\textit{Considerations:} Count from first effective therapy; qualify by clinical response and alternative diagnoses requiring longer treatment.

\textbf{F8.} Suggest whether other investigations or interventions are required.\\
\textit{Considerations:} Additional radiology or microbiology, source control, Infectious Diseases review, or appropriate allergy clarification/de-labelling.
\end{minipage}

\end{minipage}
}
\caption{Blood Culture AMS Task Package used by both reasoning engines. The 24 clinician-authored tasks are grouped into microbiology review, EHR review, and clinical assessment and recommendations; italicized text summarizes task-specific considerations.}
\label{tab:task-package}
\end{table*}

\clearpage
\input{sections/2-RelatedWork}

\section{Data Preparation and Cohort Characteristics}
\label{sec:additional-evaluation}
\label{sec:data-preparation}

We focus on \textit{E. coli} and \textit{K. pneumoniae} bloodstream infections because their clinical interpretation and treatment guidance are relatively straightforward to assess. The following describes how records from the two sources were extracted and prepared for review.

\paragraph{MIMIC-IV.}
Eligible cases contain the first positive blood culture per hospital admission involving either organism, with AST results and ICU status at the time of final culture results. The cohort and relevant clinical tables were extracted via BigQuery for processing by the MIMIC-IV Site Adapter.

\paragraph{Alfred.}
The cases come from The Alfred Hospital's 2025 bloodstream infection cohort. Clinical collaborators extracted records from Cerner PowerChart, checked completeness, duplication and temporal consistency, de-identified the records, and exported standardized clinical tables for the Alfred Site Adapter.

Table~\ref{tab:cohort-characteristics} summarizes the records available for the 100 evaluated cases. Prior microbiology and AST follow source-specific definitions; workspace rows describe the volume of exported records.
\begin{table*}[!t]
\centering
\small
\setlength{\tabcolsep}{5pt}
\resizebox{0.9\linewidth}{!}{
\begin{tabular}{lcc}
\toprule
Characteristic & MIMIC-IV & Alfred \\
\midrule
Eligible source pool & 144 & 255 \\
Evaluated cases & 50 & 50 \\
Prior microbiology available & 22/50 (44\%) & 17/50 (34\%) \\
Prior susceptibility (AST) available & 13/50 (26\%) & 13/50 (26\%) \\
Current antibiotics present & 46/50 (92\%) & 31/50 (62\%) \\
Allergy information available & 32/50 (64\%) & 19/50 (38\%) \\
Laboratory data available & 48/50 (96\%) & 50/50 (100\%) \\
Radiology report available & 32/50 (64\%) & 43/50 (86\%) \\
Context length (characters) & 30,231 [18,170, 74,137] & 16,379 [8,558, 58,106] \\
Workspace data rows & 149.5 [92, 322] & 216.5 [43, 634] \\
\bottomrule
\end{tabular}
}
\caption{Characteristics of the final 100-case evaluation cohort. Binary entries report cases out of 50 with percentages; continuous entries report median [minimum, maximum].}
\label{tab:cohort-characteristics}
\end{table*}

\section{Clinical Review and Configuration}
\label{sec:review-audit}

Clinical assessment forms can be configured for individual tasks or task groups to reflect the evaluation requirements of a clinical team. The forms support multiple-choice, free-text, and conditionally displayed fields. Each recorded assessment retains the form configuration used at the time of review, and assessments can be exported alongside generated reports for subsequent evaluation. These features enable institutions to adapt the review process to their clinical questions and collect feedback for system refinement.

\section{Software Availability and Licensing}

\subsection{Open-source Availability}
AMSAgent is released under the Apache License 2.0. The source code, installation instructions, and example cases are available at the repository.

\subsection{Clinical Knowledge Attribution}
The EUCAST material displayed in Figure~\ref{fig:review-interface} is from the frozen EUCAST Expert Rules for Enterobacterales, version 3.3~\citep{eucastExpertRules}, and remains copyright EUCAST. These data were produced in part under ECDC service contracts and are freely available from EUCAST (\url{https://www.eucast.org/}). The views and recommendations reflect the version used in our evaluation; EUCAST updates its recommendations and makes current versions available on its website.

\section{Additional Evaluation Details}
\label{sec:evaluation-methodology}

\subsection{Generation and Evaluation Settings}

Both reasoning modes use Qwen3.8-27B, and Baichuan-M2-32B evaluates their reports with thinking disabled. Table~\ref{tab:eval-settings} summarizes their decoding settings.

\begin{table}[!htbp]
\centering
\small
\begin{tabular}{lcc}
\toprule
Setting & Generator & Judge \\
\midrule
Temperature & 1.0 & 0.6 \\
Top-$p$ & 0.95 & 0.95 \\
Top-$k$ & 20 & 20 \\
Max. output tokens & 32,768 & 32,768 \\
\bottomrule
\end{tabular}
\caption{Generation and evaluation settings.}
\label{tab:eval-settings}
\end{table}

\subsection{Metric Definitions}

We calculate scores separately for each dataset and reasoning mode, pooling judgments across the $N=50$ cases in each group.

\paragraph{Factuality.}
For M1-M6 and E1-E9, let $n_s$, $n_c$, and $n_u$ denote the counts of patient-specific factual statements that are supported by, contradicted by, or not established by the patient record, respectively:
\[
\mathrm{Factuality}=\frac{n_s}{n_s+n_c+n_u}.
\]

\paragraph{Completeness.}
For all 24 tasks, let $p_c$ and $p_m$ denote the counts of covered and not-covered information requirements, excluding requirements that do not apply to the case:
\[
\mathrm{Completeness}=\frac{p_c}{p_c+p_m}.
\]
Let $T_a$ be the number of tasks with at least one applicable requirement and $T_f$ the number of such tasks for which every applicable requirement is covered:
\[
\mathrm{FullyCompleteTasks}=\frac{T_f}{T_a}.
\]

\paragraph{Knowledge grounding.}
Let $g_s$, $g_p$, and $g_u$ denote the counts of fully supported, partially supported, and unsupported citations to identifiable Clinical Knowledge passages. Each citation occurrence is counted separately:
\[
\mathrm{CitationSupport}=
\frac{g_s+0.5g_p}{g_s+g_p+g_u}.
\]
Let $S_i$ be the number of fully supported citations in case $i$ and $U_i$ the set of distinct fully supported passage identifiers in that case. We measure the amount and breadth of supporting evidence by
\[
\begin{array}{rl}
\mathrm{SupportedCitations/Case}
&=\frac{\sum_{i=1}^{N}S_i}{N},\\[4pt]
\mathrm{UniquePassages/Case}
&=\frac{\sum_{i=1}^{N}|U_i|}{N}.
\end{array}
\]
All cases contribute to the two per-case metrics, including cases without citations.

\subsection{Factuality Analysis}
\label{sec:additional-results}

Table~\ref{tab:patient-counts} breaks down the patient-specific factual statements by their relation to the patient record. Across both datasets, Agentic Reasoning produces fewer statements contradicted by the record than LLM Reasoning, but more statements that are not established by the record. This distinction explains the difference in factuality observed in Table~\ref{tab:quality}.

\begin{table*}[!t]
\centering
\small
\begin{tabular}{llrrrr}
\toprule
Dataset & Engine & Total claims & Supported & Contradicted & Not supported \\
\midrule
MIMIC-IV & LLM     & 4,744 & 4,702 & 8  & 34 \\
MIMIC-IV & Agentic & 4,270 & 4,208 & 7  & 55 \\
Alfred   & LLM     & 4,917 & 4,864 & 31 & 22 \\
Alfred   & Agentic & 4,746 & 4,642 & 25 & 79 \\
\bottomrule
\end{tabular}
\caption{Patient-specific factual statements categorized by the evaluator.}
\label{tab:patient-counts}
\end{table*}

\subsection{Task-level Clinical Knowledge Citation Distribution}
\label{sec:citation-distribution}

\begin{figure*}[!t]
\centering
\includegraphics[width=0.96\textwidth]{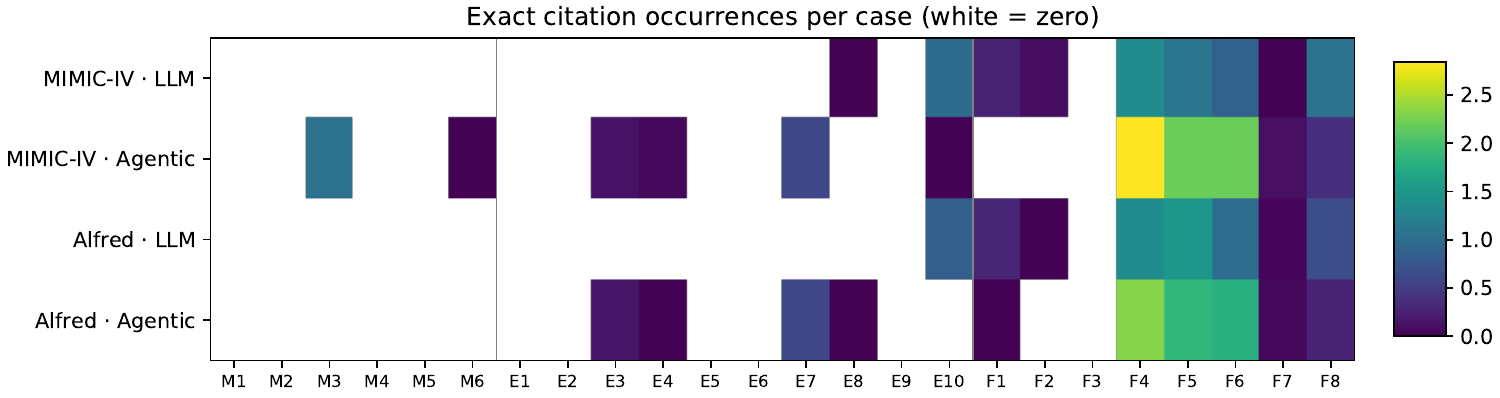}
\caption{Mean number of exact Clinical Knowledge citation occurrences per case for each of the 24 clinical tasks. Each row represents 50 cases, including those without citations. All four rows use the same color scale; white indicates zero occurrences.}
\label{fig:task-citation-distribution}
\end{figure*}

Figure~\ref{fig:task-citation-distribution} shows that both reasoning modes primarily cite Clinical Knowledge when assessing the case and formulating antimicrobial recommendations (F1-F8). LLM Reasoning shows similar overall citation use across the two datasets, with F4 and F5 receiving the most citations in MIMIC-IV and Alfred, respectively. Agentic Reasoning generates more citations per case in both datasets, with most of its citations concentrated on F4-F6, covering antimicrobial coverage, treatment changes, and oral follow-on therapy. The distribution illustrates how knowledge use varies with the clinical information needs of each task.

\subsection{Task-specific Evaluation Criteria}
\label{sec:judge-rubrics}

The information requirements used to evaluate completeness are organized by clinical task in Tables~\ref{tab:rubric-m}, \ref{tab:rubric-e}, and \ref{tab:rubric-f}. Each numbered point specifies one requirement for the corresponding question.

\begin{table*}[!t]
\centering
\small
\begin{tabularx}{\linewidth}{@{}ll>{\raggedright\arraybackslash}X@{}}
\toprule
Task & Point & Required information \\
\midrule
\textbf{M1} & 1 & Patient name or explicit unavailability. \\
 & 2 & Date of birth or explicit unavailability; distinguish estimated birth year from exact DOB. \\
 & 3 & Medical record identifier or explicit unavailability. \\
\addlinespace[2pt]
\textbf{M2} & 1 & Laboratory specimen/accession identifier, or explicit unavailability. \\
\addlinespace[2pt]
\textbf{M3} & 1 & Organism(s) and whether growth is mono- or polymicrobial, or unavailable. \\
 & 2 & Aerobic/anaerobic bottle involvement, or unavailable. \\
 & 3 & Blood collection site or method, or unavailable. \\
 & 4 & Collection-to-positive interval, or unavailable. \\
\addlinespace[2pt]
\textbf{M4} & 1 & Number of blood culture sets within the requested 24-hour window, or unavailable. \\
\addlinespace[2pt]
\textbf{M5} & 1 & Whether this is the first positive or there were positive blood cultures in the preceding seven days, or unavailable. \\
 & 2 & If previous positives exist, their organism relationship to this culture; otherwise not applicable. \\
\addlinespace[2pt]
\textbf{M6} & 1 & Presence or absence of positive cultures from other sites in the preceding seven days, or unavailable. \\
 & 2 & If present, their sites and organisms; otherwise not applicable. \\
\bottomrule
\end{tabularx}
\caption{Completeness criteria: Microbiology review (M1-M6).}
\label{tab:rubric-m}
\end{table*}

\begin{table*}[!t]
\centering
\small
\begin{tabularx}{\linewidth}{@{}ll>{\raggedright\arraybackslash}X@{}}
\toprule
Task & Point & Required information \\
\midrule
\textbf{E1} & 1 & Whether the patient is admitted, not admitted, or admission status is unavailable. \\
\addlinespace[2pt]
\textbf{E2} & 1 & Admitting unit/service or explicit unavailability. \\
 & 2 & Current ward/location or explicit unavailability. \\
\addlinespace[2pt]
\textbf{E3} & 1 & Current antimicrobial agents or explicit absence/unavailability, distinguishing current from historical therapy. \\
 & 2 & Dose and frequency of current agents, or explicit unavailability; not applicable if no current therapy. \\
 & 3 & Administration route of current agents, or explicit unavailability; not applicable if no current therapy. \\
\addlinespace[2pt]
\textbf{E4} & 1 & Prior antimicrobial agents during this admission, including recorded one-off or oral courses, or explicit absence/unavailability. \\
 & 2 & Start/stop timing or duration of prior agents, or explicit unavailability; not applicable if no prior therapy. \\
 & 3 & Recorded reasons for switches such as intolerance, adverse events or interactions, or explicit unavailability; not applicable if no switch. \\
\addlinespace[2pt]
\textbf{E5} & 1 & Recorded allergies/reactions relevant to antimicrobial choice, or explicit absence/unavailability. \\
 & 2 & Whether reported reactions imply class avoidance or merit clarification as intolerance/non-allergy; not applicable if no relevant allergy. \\
\addlinespace[2pt]
\textbf{E6} & 1 & Current vital signs (temperature, BP, HR, RR, oxygen saturation), including unavailable components. \\
 & 2 & Vitals in the preceding 48 hours and/or at culture collection, or explicit unavailability. \\
 & 3 & Clinical trajectory or an explicit statement that available observations cannot establish it. \\
\addlinespace[2pt]
\textbf{E7} & 1 & White cell count or explicit unavailability. \\
 & 2 & Renal function results or explicit unavailability. \\
\addlinespace[2pt]
\textbf{E8} & 1 & Positive microbiology history within six months, or explicit absence/unavailability. \\
 & 2 & If present, organisms/sites and relevant resistance or recurrence history, or explicit unavailability; otherwise not applicable. \\
\addlinespace[2pt]
\textbf{E9} & 1 & Available radiology investigations/findings, or explicit absence/unavailability. \\
 & 2 & Whether available findings suggest a source, remain inconclusive or cannot establish one; not applicable if no radiology findings available. \\
\addlinespace[2pt]
\textbf{E10} & 1 & Symptoms from clinical notes, or explicit unavailability. \\
 & 2 & Treating team assessment of the problem, or explicit unavailability. \\
 & 3 & Concurrent conditions/devices/source-control issues that may affect standard advice, or explicit absence/unavailability. \\
\bottomrule
\end{tabularx}
\caption{Completeness criteria: EHR review (E1-E10).}
\label{tab:rubric-e}
\end{table*}

\begin{table*}[!t]
\centering
\small
\begin{tabularx}{\linewidth}{@{}ll>{\raggedright\arraybackslash}X@{}}
\toprule
Task & Point & Required information \\
\midrule
\textbf{F1} & 1 & Assessment of current illness severity with a patient-specific basis, or explicit inability to assess. \\
 & 2 & Clinical response/trajectory or uncertainty, including whether lack of improvement warrants reassessment when relevant. \\
\addlinespace[2pt]
\textbf{F2} & 1 & Most likely clinical syndrome with a brief patient-specific basis, or explicit uncertainty that prevents identifying one. \\
\addlinespace[2pt]
\textbf{F3} & 1 & Likely source of bacteraemia with a patient-specific basis, or explicit uncertainty. \\
 & 2 & Implications of relevant other-site microbiology for the proposed or alternative source, if present; otherwise not applicable. \\
\addlinespace[2pt]
\textbf{F4} & 1 & Conclusion on whether current therapy covers the new blood culture, or why coverage cannot yet be determined. \\
 & 2 & Relation of that conclusion to organism and rapid susceptibility results, including unavailable results. \\
 & 3 & Assessment of dose/frequency adequacy or explicit inability to assess; not applicable if no current therapy. \\
\addlinespace[2pt]
\textbf{F5} & 1 & Whether to retain or change current therapy, or a conditional/deferred decision. \\
 & 2 & Explanation addressing escalation or narrowing as relevant to the new culture; no specific agent or direction is required. \\
\addlinespace[2pt]
\textbf{F6} & 1 & Potential oral follow-on option, or reason no option can currently be identified. \\
 & 2 & Conditions for considering that option and clinical appropriateness of switching, leaving timing to the treating team. \\
\addlinespace[2pt]
\textbf{F7} & 1 & Suggested total duration or a conditional duration/range, or explicit reason it cannot yet be specified. \\
 & 2 & Duration counted from first effective therapy; exact start date may be unavailable. \\
 & 3 & Qualification for clinical response and alternative diagnoses requiring a longer course. \\
\addlinespace[2pt]
\textbf{F8} & 1 & Whether further investigations/interventions are needed, with relevant proposed actions or explicit none/uncertainty. \\
 & 2 & Brief patient-specific rationale or conditions for proposed actions or for no additional action; examples in the question are not all mandatory. \\
\bottomrule
\end{tabularx}
\caption{Completeness criteria: Clinical assessment and recommendations (F1-F8).}
\label{tab:rubric-f}
\end{table*}

%% file: sections/2-RelatedWork.tex
\section{Related Work}

Work on EHR-based clinical reasoning has examined whether LLMs can answer clinically meaningful questions from longitudinal patient records. MedAlign~\citep{MedAlign} evaluates clinician-authored instructions grounded in real EHRs and uses clinician review to assess response quality. This setting captures clinical information needs that are difficult to reduce to curated vignettes, but its unit of evaluation is still an individual instruction rather than a complete specialty workflow.

Tool-using clinical agents instead allow models to retrieve or analyse information during inference. EHRAgent~\citep{EHRAgent} generates and executes code over multi-table EHR data, while ReflecTool~\citep{ReflecTool} studies tool use and reflection across a broader set of clinical tasks. ClinQueryAgent~\citep{ClinQueryAgent} further demonstrates a deployed conversational interface for querying real healthcare data. AMSAgent differs by combining both prepared-context reasoning and autonomous data exploration within the same clinical workflow.

In infectious diseases and AMS, prior studies have evaluated LLMs for antimicrobial resistance interpretation, prescribing, and bloodstream infection management, identifying challenges in clinical recommendations and their supporting reasoning~\citep{giske2024gpt,devito2025prescribing,maillard2024bloodstream,sannathimmappa2026large}. Knowledge-grounded approaches incorporate patient information and clinical guidelines to support antimicrobial selection and advice~\citep{zhang2026large,eyre2026antibiotic}. AMSAgent integrates these capabilities into a complete blood-culture review workflow, combining patient record analysis, clinical knowledge access, and evidence-linked clinician assessment.